\documentclass[10pt,twocolumn,letterpaper]{article}
\usepackage[pagenumbers]{fcp}
\usepackage[T1]{fontenc}
\usepackage[utf8]{inputenc}
\usepackage{multirow}
\usepackage{adjustbox}
\usepackage{mathtools}
\usepackage{microtype}
\usepackage{placeins}
\usepackage{enumitem}
\setlist[itemize]{leftmargin=*,nosep}
\graphicspath{{figures/}}

\newcommand{\tablefont}{\small\rmfamily\setlength{\tabcolsep}{1.25pt}\renewcommand{\arraystretch}{1.03}}

\AtBeginDocument{%
  \ifdefined\FCPNoLineNumbers
  \fi
}

\newlength{\paperdisplayskip}
\newlength{\papercaptionskip}
\newlength{\paperpanelskip}
\usepackage{float}

\makeatletter
\patchcmd{\@maketitle}{\vskip .375in}{\vskip 0pt}{}{}
\patchcmd{\@maketitle}{\vspace*{24pt}}{\vspace*{12pt}}{}{}
\patchcmd{\@maketitle}{\vspace*{12pt}\end{center}}{\vspace*{6pt}\end{center}}{}{}
\makeatother

\AtBeginEnvironment{thebibliography}{\interlinepenalty=10000}

\usepackage{stfloats}
\usepackage{needspace}
\usepackage{flushend}
\definecolor{cvprblue}{rgb}{0.21,0.49,0.74}
\usepackage[pagebackref,breaklinks,colorlinks,allcolors=cvprblue]{hyperref}
\def\confName{CVPR}
\def\confYear{2027}
\title{Imagine Beyond, Plan the Next:\\Future-Context Planning with Latent World Models}
\author{%
  Zichen Ai\textsuperscript{\(\ast\)} \quad
  Shaobo Yang\textsuperscript{\(\ast\)} \quad
  Yuhao Sun \quad Hongtong Li\\
  Ziyang Ma \quad Jiatong Du \quad
  Shixian Wang \quad Bin Fang\textsuperscript{\textdagger}\\[2pt]
  {\normalsize
  \begin{tabular}{@{}c@{}}
    Beijing University of Posts and Telecommunications\\
    {\small\texttt{\{aizichen,yangshaobo,fangbin1120\}@bupt.edu.cn}}\\
    {\footnotesize\textsuperscript{\(\ast\)}Equal contribution.\quad
     \textsuperscript{\textdagger}Corresponding author.}\\
    {\small\hypersetup{urlcolor=black}\href{https://github.com/TexasOmertosa/FCP}{\raisebox{-0.12em}{\includegraphics[height=0.9em]{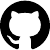}}\enspace\textbf{Code}}\qquad\href{https://huggingface.co/stardust8979/FCP-weights}{\raisebox{-0.15em}{\includegraphics[height=1em]{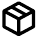}}\enspace\textbf{Model}}}
  \end{tabular}}%
}
\hypersetup{
  pdftitle={Imagine Beyond, Plan the Next: Future-Context Planning with Latent World Models},
  pdfauthor={Zichen Ai, Shaobo Yang, Yuhao Sun, Hongtong Li, Ziyang Ma, Jiatong Du, Shixian Wang, Bin Fang}
}
\begin{document}
\maketitle
\begin{abstract}
Latent world models support visual planning by predicting action consequences in compact representation spaces. In long-horizon tasks, longer action-conditioned rollouts accumulate model error, while matching a distant goal over a short horizon provides insufficient guidance for intermediate behavior. To guide planning with latent world models toward long-horizon task completion, we propose Future Context Planning (FCP), which uses predicted future context to generate locally executable subgoals consistent with subsequent task progress. A Future Context Generator jointly predicts sparse later states, and an independent Future-Guided Subgoal Solver holds them fixed to condition every velocity update that generates the next target. The frozen world model scores candidate action sequences against this target to select local actions. Observation feedback updates both stages after execution. Across six simulated manipulation and navigation settings, readout analyses show the predictive utility of future context, structural comparisons support decomposed solving, and executed trajectories connect these improvements to subsequent progress and task completion. For manipulation, FCP-Generated improves Scene2 success from 48.67\% with SAGE, the strongest evaluated existing baseline, to 70.67\%. For navigation on FourRoom at $H=100$, FCP-True achieves 100\% success compared with 26\% for H-JEPA. FCP completes 39 of 50 physical PushT trials.
\end{abstract}

\begin{figure}[t]
  \centering
  \includegraphics[width=\linewidth]{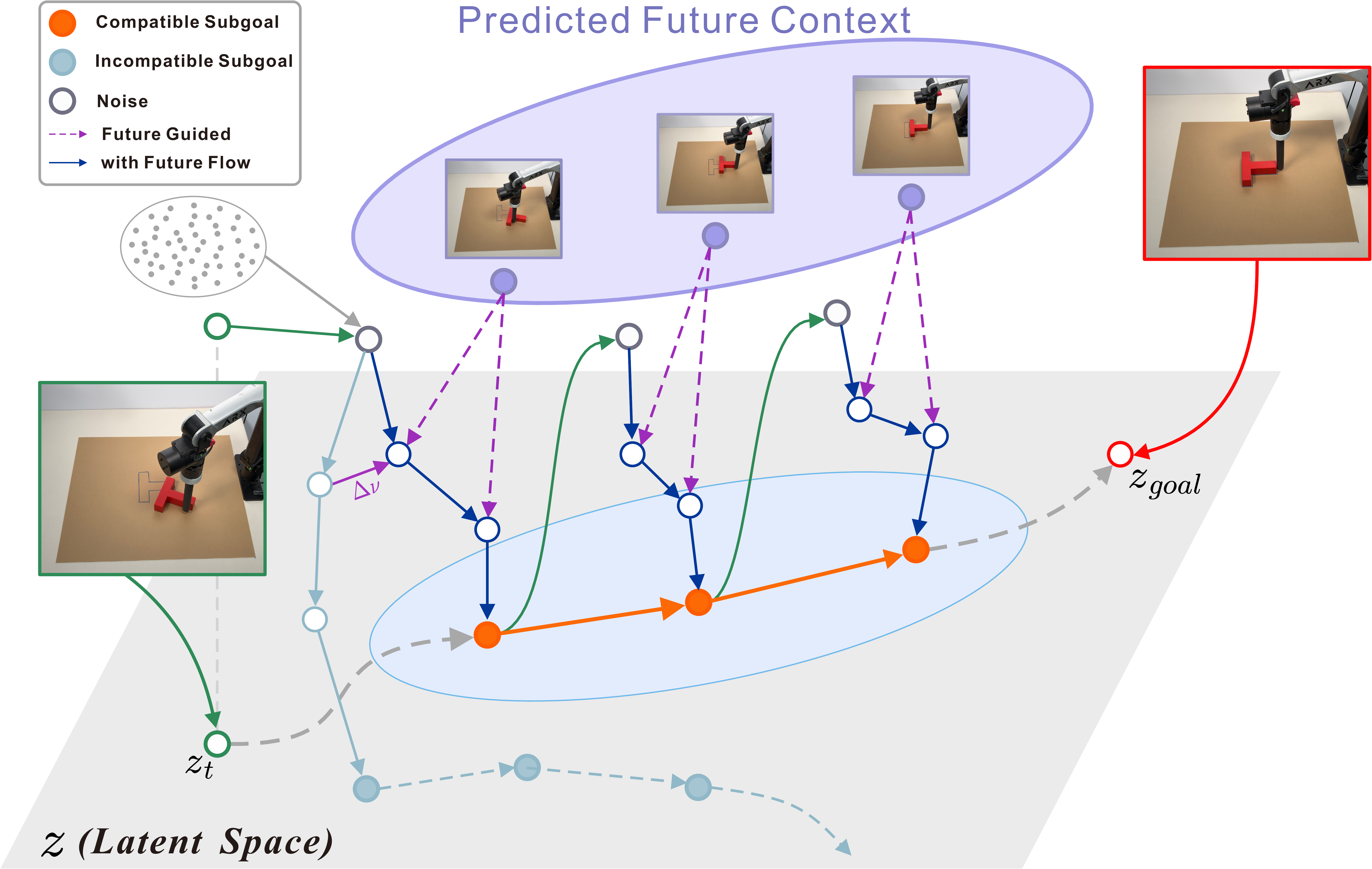}
  \caption{\textbf{Future-guided subgoal generation in latent space.} Current and goal observations are encoded as $z_t$ and $z_{\mathrm{goal}}$. Predicted future latent states (purple) provide fixed conditions for the generation flow (blue), which transforms sampled noise (gray circles) into a subgoal representation. Purple dashed arrows indicate future conditioning, and $\Delta v$ illustrates its effect on the latent velocity field. Orange and light-blue nodes represent subgoals compatible and incompatible with the predicted continuation, respectively. Green curved arrows indicate successive replanning cycles as new observations update the current latent state. Image insets illustrate the corresponding observations.}
  \label{fig:overview}
\end{figure}
\section{Introduction}
\label{sec:intro}

Latent world models offer a predictive representation space for visual planning. By encoding observations and modeling their evolution under actions, they support goal-directed control through action optimization in latent space~\cite{dinowm,lewm}. Extending this approach to long-horizon tasks remains challenging. Longer action-conditioned rollouts accumulate prediction errors, while final-goal matching within a limited horizon provides insufficient guidance for intermediate behavior. Local targets therefore need to reflect how the rest of the task may unfold.

Recent methods improve long-horizon planning through temporal abstraction and subgoal prediction. Hierarchical world models use coarse predictions to guide lower-level planning~\cite{hwm,hjepa}, while SAGE generates local subgoals and uses a frozen world model for action optimization~\cite{sage}. These methods provide intermediate targets for lower-level planning. However, choosing a near-term target depends not only on how easily it can be reached, but also on whether the task can continue to progress from that state. We therefore study how to explicitly incorporate information about the remaining task progression into subgoal generation, so that near-term decisions support long-term goal achievement.

Our core insight is that future states and near-term subgoals play complementary roles in visual planning. A subgoal specifies the next state the agent should reach, while predicted future states provide a candidate continuation beyond that state, guiding subgoal generation to account for subsequent task progress (Figure~\ref{fig:overview}).

\begingroup
\widowpenalty=10000
Our analyses support this intuition: future latent representations facilitate the prediction of near-term latent state changes. This observation motivates using predicted future states as explicit conditioning information for local subgoal generation.\par
\endgroup

Building on this insight, we propose \emph{Future Context Planning (FCP)}, a closed-loop framework that decouples future-context generation from near-term subgoal solving. Given the current observation and final goal, a Future Context Generator (FCG) jointly predicts an ordered sequence of future latent states representing a candidate task continuation. An independent Future-Guided Subgoal Solver (FGSS) then generates the next local target, conditioning every velocity update on this fixed future context. Both modules use conditional flow matching~\cite{flowmatching}. By separating the representation of subsequent task progression from immediate target generation, FCP explicitly connects long-term context with short-horizon planning.

The resulting target is passed to the frozen action-conditioned world model, which predicts the outcomes of candidate action sequences. The predicted outcomes guide action selection toward the target. After executing a local action segment, the agent obtains a new observation and regenerates both future context and the near-term subgoal. This feedback loop connects future-conditioned target solving to short-horizon world-model control (Figure~\ref{fig:architecture}).

Our contributions are threefold:
\begin{itemize}
    \item \textbf{Future Context Planning.} We introduce a closed-loop visual planning framework that incorporates predicted task continuations into near-term target selection, connecting long-term objectives with local action planning through a frozen latent world model.
    \item \textbf{Decomposed future generation and subgoal solving.} FCG completes future-context generation before an independent FGSS generates the near-term target. The future context remains fixed throughout every solver update, providing a consistent reference during iterative subgoal generation.
    \item \textbf{Simulation and physical evaluation.} Prediction diagnostics, structural comparisons, and closed-loop execution experiments across six simulated environments evaluate the predictive utility of future context, the effect of decomposition, and task progress and completion. FCP-Generated achieves 78\% success over 50 physical PushT trials.
\end{itemize}

\section{Related Work}
\label{sec:related}

\subsection{Latent World Models}
PlaNet performs online planning with learned latent dynamics~\cite{planet}, Dreamer learns policies from imagined latent trajectories~\cite{dreamer}, and TD-MPC combines short-horizon latent search with terminal value estimates~\cite{tdmpc}. DINO-WM learns dynamics over pretrained DINOv2 patch features and optimizes actions toward visual goals~\cite{dinowm}. LeWM jointly trains an encoder and latent predictor from pixels, combining next-embedding prediction with Gaussian representation regularization~\cite{lewm}; Sub-JEPA extends regularization through random subspaces~\cite{subjepa}. Hamiltonian JEPA separates perceptual and control representations and models action-conditioned transitions with dissipative port-Hamiltonian dynamics~\cite{hamiltonian}.

Hierarchical world models learn predictive structure across temporal scales. HWM combines multi-timescale dynamics and macro-actions in a shared latent space~\cite{hwm}, while H-JEPA uses coarse predictions as targets for lower-level planning~\cite{hjepa}.

\subsection{Generative Planning}
Sequence models formulate decision-making through predictions of actions or trajectories~\cite{decisiontransformer,trajectorytransformer}. Diffusion models~\cite{ddpm} provide another route: Diffuser and Decision Diffuser condition generated trajectories on task objectives, while Hierarchical Diffuser generates sparse subgoals and local trajectories between adjacent endpoints~\cite{diffuser,decisiondiffuser,hdiffuser}. Flow matching and rectified flow learn continuous generative dynamics through velocity regression, providing an alternative to iterative denoising~\cite{flowmatching,rectifiedflow,cfm}.

Recent methods use generated subgoals for goal-conditioned control. CoGHP autoregressively generates latent subgoals followed by actions, LBP predicts subgoals backward from the final goal, and SAGE generates local targets for action proposals and evaluation through a frozen world model~\cite{coghp,lbp,sage}. 

FCP generates a candidate continuation as fixed context for an independent subgoal solver. These future states guide every target update rather than prescribing waypoints to execute, separating subsequent task progress from the immediate target for local planning.

\begin{figure*}[t]
  \centering
  \includegraphics[width=\linewidth]{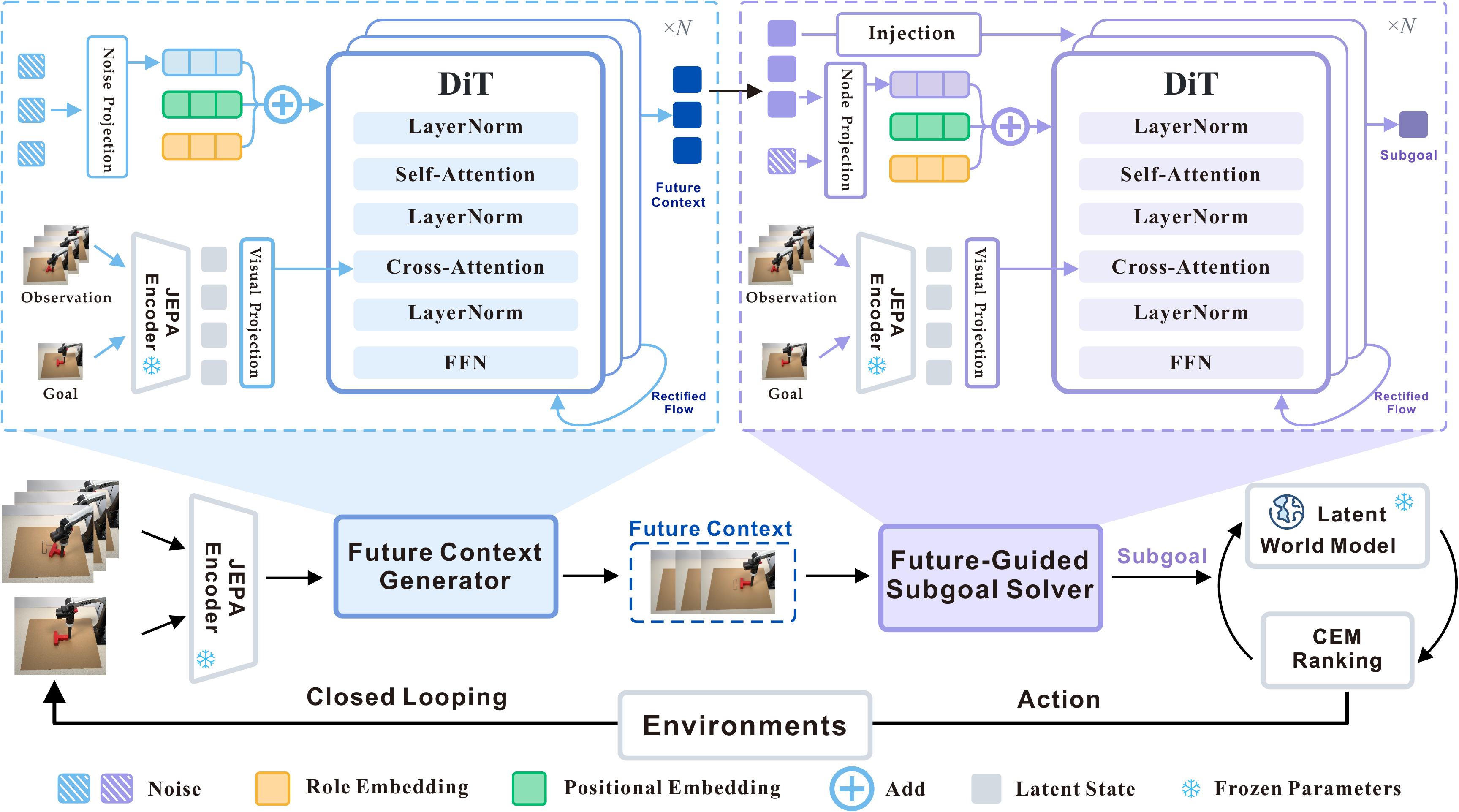}
  \caption{\textbf{Future Context Planning (FCP).} Top: the frozen encoder maps current and goal observations to latent features. FCG (left) generates an ordered future context, which FGSS (right) holds fixed while generating the near-term subgoal. Each module uses $N=6$ flow-time-conditioned Transformer (DiT) blocks with node self-attention, cross-attention to observation and goal features, and feed-forward networks (FFNs). Projected latent nodes receive role and positional embeddings. FGSS injects future features in blocks 5 and 6. Curved arrows indicate flow integration. Bottom: conditioned on the current observation and subgoal, a frozen action prior initializes CEM action search. The frozen world model predicts candidate terminal states. CEM ranks action sequences by the latent distance between their predicted terminal states and the subgoal, selects elites, and updates the sampling distribution. The controller executes an initial segment of the selected sequence and replans from new observations. Snowflakes denote frozen parameters; future images illustrate predicted latent states.}
  \label{fig:architecture}
\end{figure*}
\section{Method}
\label{sec:method}

\subsection{Problem Formulation and Preliminaries}
\label{sec:formulation}
Given initial and goal observations $o_0$ and $o_g$, the agent acts until reaching the goal or exhausting its budget. At control step $t$, it selects action $a_t$ using observation feedback $o_t$.

A latent world model comprises an observation encoder $E$ and action-conditioned latent predictor $f$. The encodings $z_t=E(o_t)$ and $z_g=E(o_g)$ lie in $\mathbb R^d$, where $d$ is the latent dimension. A hat denotes a prediction.
Let $h_t$ denote the recent latent-state and action history required by the dynamics model, and $c_t$ the current encoded observation or causal observation history supplied to the upper planner. For an action block of $\kappa$ control steps, $f$ predicts $\hat z_{t+\kappa}=f(h_t,a_{t:t+\kappa-1})$, supervised by $E(o_{t+\kappa})$; the colon denotes consecutive actions.

At planning time, the planner proposes candidate action sequences with search horizon $L$ control steps, $\mathbf a_t=(a_t,\ldots,a_{t+L-1})$, with autoregressive terminal prediction $\hat z_{t+L}=\operatorname{Roll}_f(h_t,\mathbf a_t)$.
For a latent target $y_t$, the planner evaluates each candidate using
\begin{equation}
 J(\mathbf a_t;y_t)
 =D\!\left(\operatorname{Roll}_f(h_t,\mathbf a_t),y_t\right).
 \label{eq:local-cost}
\end{equation}
Here $D(\cdot,\cdot)$ measures the matching error between two latent states, and $J$ is the resulting candidate cost; lower values are preferred. Direct goal matching sets $y_t=z_g$.

Our objective is to learn an upper-level model that generates $y_t$ from $c_t$ and $z_g$ to support subsequent task progress through this lower-level interface.
The world model remains frozen during upper-level model training and deployment.

\subsection{Decomposing Future and Subgoal Generation}
\label{sec:decomposition}
Let $z^+$ denote a near-term subgoal and $F\in\mathbb R^{K\times d}$ an ordered context of $K$ future states; their replanning index $t$ is omitted. Subgoal-Only Generation (Subgoal-Only) models $p_{\mathrm{SO}}(z^+\mid c_t,z_g)$ without explicitly generating later states. Joint Future--Subgoal Generation (Joint) models $p_{\mathrm{Joint}}(F,z^+\mid c_t,z_g)$ through one flow that updates both together.

FCP instead uses a Future Context Generator (FCG) and a Future-Guided Subgoal Solver (FGSS) with separate parameters $\phi$ and $\theta$ (Fig.~\ref{fig:architecture}):
\begingroup
\thinmuskip=1mu\medmuskip=2mu\thickmuskip=2mu
\begin{equation}
 p_{\phi,\theta}(F,z^+\mid c_t,z_g)
 =p_\phi(F\mid c_t,z_g)\,p_\theta(z^+\mid c_t,z_g,F).
 \label{eq:factorization}
\end{equation}
\endgroup
The conditional densities are implemented in stages: FCG completes the future context before FGSS generates the subgoal, giving every solver update a fixed candidate continuation that describes subsequent task progress.

\subsection{Future Context Generator}
\label{sec:fcg}
Let $s\in[0,1]$ be dimensionless flow time, distinct from $t$. FCG integrates its velocity field $v_\phi$ over the evolving future context $F_s$ from independent standard-normal entries $\epsilon_F$:
\begin{equation}
 \frac{dF_s}{ds}=v_\phi(F_s,s\mid c_t,z_g),
 \quad F_0=\epsilon_F,\quad \hat F=F_1.
 \label{eq:fcg-flow}
\end{equation}
The velocity field updates all $K$ nodes jointly. At each flow update, the evolving future latent nodes are linearly projected into tokens, and role and positional embeddings are added elementwise. Observation and goal features from the shared frozen encoder are projected into conditioning memory tokens.

FCG uses six Transformer blocks~\cite{transformer} with node self-attention, cross-attention to observation--goal memory, and feed-forward layers, all modulated by flow time. These operations couple future nodes while conditioning on the observed state and goal.

\subsection{Future-Guided Subgoal Solver}
\label{sec:fgss}
With separate parameters $\theta$, FGSS integrates velocity field $u_\theta$ over the evolving subgoal $x_s$ from independent noise $\epsilon_z\sim\mathcal N(0,I_d)$, where $I_d$ is the identity matrix:
\begin{equation}
 \frac{dx_s}{ds}=u_\theta(x_s,s\mid c_t,z_g,\hat F),
 \quad x_0=\epsilon_z,\quad \hat z^+=x_1.
 \label{eq:fgss-flow}
\end{equation}
The future latent values $\hat F$ remain fixed, while $x_s$ evolves toward the next execution target. A separate six-block Transformer incorporates future context through two conditioning paths.

\paragraph{Node attention.}
The evolving target and fixed future latent nodes are linearly projected to form a query-token sequence. Role embeddings distinguish the target from future nodes, and positional embeddings identify their order; both are added elementwise to the projected tokens. Self-attention lets the target access individual future states; cross-attention reads the observation and goal memory. Each velocity evaluation recomputes hidden features and outputs only the near-term velocity; the future latent values remain fixed.

\paragraph{Future-feature injection.}
Flattening the future sequence with $\operatorname{vec}$ supplies a context vector $q\in\mathbb R^{d_h}$, where $d_h=512$ is the hidden width:
\begin{equation}
 q=\operatorname{LayerNorm}\!\left(\operatorname{MLP}(\operatorname{vec}(\hat F))\right).
 \label{eq:future-encoder}
\end{equation}
The multilayer perceptron (MLP) uses a linear--SiLU--linear mapping followed by layer normalization~\cite{layernorm}. In blocks 5 and 6, a learnable linear projection $W_\ell$ and injection weight $\alpha=0.1$ update the target feature before the feed-forward network:
\begin{equation}
 \tilde b^{(\ell)}=b^{(\ell)}+\alpha W_\ell q,\qquad \alpha=0.1.
 \label{eq:future-injection}
\end{equation}
Here $b^{(\ell)}$ and $\tilde b^{(\ell)}$ denote the normalized, flow-time-modulated target feature before injection and its updated value. Two-view configurations apply this injection to both target-view tokens.

\subsection{Training and Single-Sample Generation}
\label{sec:training}

Frozen $E$ encodes sampled demonstration windows. For an interior window, $H$ is the goal offset and $\Delta$ the subgoal offset, both measured in sampled trajectory steps, with $1\leq\Delta<H$. The labels are $z_g=z_{t+H}$, $z^+=z_{t+\Delta}$, and
\begin{equation}
 \begin{gathered}
 F=(z_{t+\tau_1},\ldots,z_{t+\tau_K}),\\
 \Delta\leq\tau_1\leq\cdots\leq\tau_K\leq H.
 \end{gathered}
 \label{eq:future-context}
\end{equation}
For $j=1,\ldots,K$, the integer future offset is
\begin{equation}
 \tau_j=\Delta+\operatorname{round}\!\left(\frac{j(H-\Delta)}{K+1}\right).
 \label{eq:future-layout}
\end{equation}
Future nodes are temporally ordered between the near-term subgoal and final goal; nearest-integer rounding can produce repeated indices. Offsets define supervision; deployment uses $c_t$ and $z_g$.

Both modules use conditional flow matching in absolute latent coordinates~\cite{flowmatching,cfm}. We interpolate linearly from Gaussian noise to the target and regress the path velocity~\cite{rectifiedflow}. For a target $Y$, same-shaped standard Gaussian noise $\epsilon$, and uniformly sampled $s\sim\mathcal U[0,1]$, the interpolant $X_s$ and target velocity $U$ are
\begin{equation}
 X_s=(1-s)\epsilon+sY,\qquad U=Y-\epsilon.
 \label{eq:flow-path}
\end{equation}
Expectations average over training windows, noise, flow time, and sampled conditions where applicable; $\|\cdot\|_2^2$ sums squared latent entries, flattening matrices. The losses below average per entry. FCG uses $Y=F$ and minimizes
\begin{equation}
 \mathcal L_{\mathrm{FCG}}=\frac{1}{Kd}\mathbb E\|v_\phi(X_s,s\mid c_t,z_g)-U\|_2^2.
 \label{eq:fcg-loss}
\end{equation}
We then freeze FCG and train FGSS with its own parameters, using $Y=z^+$ and future condition $\mathcal C$:
\begin{equation}
 \mathcal L_{\mathrm{FGSS}}=\frac{1}{d}\mathbb E\|u_\theta(X_s,s\mid c_t,z_g,\mathcal C)-U\|_2^2.
 \label{eq:fgss-loss}
\end{equation}
FCP-True uses demonstrated context $\mathcal C=F$ during solver training; FCP-Generated uses generated context $\mathcal C=\hat F$ from the frozen FCG. Both supervise the demonstrated near-term state and use generated context for validation and deployment.

We use $N_{\mathrm E}$ explicit Euler steps for each flow, first generating the future context and then the subgoal under this fixed context. Each complete sample independently draws both initial noises and performs both integrations. Both modules are optimized with AdamW~\cite{adamw}.

\begin{table*}[!tbp]
\centering
\caption{\textbf{Long-horizon completion and structural ablations.} Success (\%, $\uparrow$). Full task reports overall success on 440 complete PushT tasks. Segmented PushT and Cube use three evaluation seeds, with 600 trials per seed: 100 tasks at each goal offset $H\in\{25,50,75,100,125,150\}$. Success is first averaged over the six offsets within each seed, then across the three seeds. Scene2, Caddy, and AntMaze each use three evaluation seeds with 50 trials per seed. FourRoom reports success on 50 tasks at each $H\in\{75,100,125\}$. Where reported, $\pm$ denotes the sample standard deviation across the three seed-level results. Bold and underlines mark the best and second-best means; dashes indicate unreported results.}
\label{tab:main}
\tablefont
\hypersetup{citecolor=black}
\begin{tabular*}{\linewidth}{@{\extracolsep{\fill}}lrrrrrrrrr@{}}
\toprule
 & \multicolumn{2}{c}{PushT} & \multicolumn{1}{c}{Cube} & \multicolumn{2}{c}{LIBERO} & \multicolumn{1}{c}{AntMaze} & \multicolumn{3}{c}{FourRoom ($H$)} \\
\cmidrule(lr){2-3}\cmidrule(lr){5-6}\cmidrule(lr){8-10}
Method & \multicolumn{1}{c}{Full task} & \multicolumn{1}{c}{Segmented} & \multicolumn{1}{c}{Segmented} & \multicolumn{1}{c}{Scene2} & \multicolumn{1}{c}{Caddy} & \multicolumn{1}{c}{D3} & \multicolumn{1}{c}{75} & \multicolumn{1}{c}{100} & \multicolumn{1}{c}{125} \\
\midrule
\multicolumn{10}{l}{\emph{Baselines}} \\
LeWM~\cite{lewm} & $1.14$ & $29.78\!\pm\!0.59$ & $51.00\!\pm\!2.96$ & $0.00\!\pm\!0.00$ & $0.00\!\pm\!0.00$ & $18.00\!\pm\!5.29$ & $40.00$ & $0.00$ & $0.00$ \\
HWM~\cite{hwm} & $34.77$ & $52.61\!\pm\!1.13$ & $52.39\!\pm\!1.42$ & \textemdash & \textemdash & $36.00\!\pm\!3.46$ & $\mathbf{100.00}$ & $4.00$ & $0.00$ \\
H-JEPA~\cite{hjepa} & $35.00$ & $48.22\!\pm\!0.92$ & $46.89\!\pm\!2.47$ & \textemdash & \textemdash & $70.00\!\pm\!8.00$ & $96.00$ & $26.00$ & $0.00$ \\
SAGE~\cite{sage} & $46.59$ & $74.72\!\pm\!1.54$ & $82.00\!\pm\!0.58$ & $48.67\!\pm\!1.15$ & $58.00\!\pm\!7.21$ & \textemdash & \textemdash & \textemdash & \textemdash \\
Diffuser~\cite{diffuser} & $7.95$ & $23.39\!\pm\!0.59$ & $67.89\!\pm\!1.77$ & $31.33\!\pm\!3.06$ & $54.67\!\pm\!4.16$ & \textemdash & \textemdash & \textemdash & \textemdash \\
LBP~\cite{lbp} & $59.55$ & $58.83\!\pm\!2.36$ & $62.33\!\pm\!1.04$ & $29.33\!\pm\!9.87$ & $36.00\!\pm\!5.29$ & \textemdash & \textemdash & \textemdash & \textemdash \\
CoGHP~\cite{coghp} & $68.18$ & $73.44\!\pm\!2.67$ & $75.83\!\pm\!2.77$ & $41.33\!\pm\!1.15$ & $45.33\!\pm\!4.16$ & \textemdash & \textemdash & \textemdash & \textemdash \\
\midrule
\multicolumn{10}{l}{\emph{FCP and its ablations}} \\
Subgoal-Only & $54.32$ & $78.78\!\pm\!1.13$ & $86.22\!\pm\!1.27$ & $55.33\!\pm\!3.06$ & $60.00\!\pm\!5.29$ & $78.67\!\pm\!4.16$ & $80.00$ & $84.00$ & $14.00$ \\
Joint & $80.23$ & $87.78\!\pm\!0.42$ & $88.22\!\pm\!1.08$ & $58.00\!\pm\!5.29$ & $61.33\!\pm\!7.02$ & $84.67\!\pm\!2.31$ & $86.00$ & $88.00$ & $34.00$ \\
FCP-True & $\mathbf{86.82}$ & $\mathbf{90.72\!\pm\!0.67}$ & $\mathbf{90.22\!\pm\!1.77}$ & $\underline{61.33\!\pm\!3.06}$ & $\underline{66.00\!\pm\!5.29}$ & $\mathbf{97.33\!\pm\!1.15}$ & $\underline{98.00}$ & $\mathbf{100.00}$ & $\underline{52.00}$ \\
FCP-Generated & $\underline{83.18}$ & $\underline{90.11\!\pm\!1.42}$ & $\underline{89.61\!\pm\!0.51}$ & $\mathbf{70.67\!\pm\!1.15}$ & $\mathbf{74.67\!\pm\!1.15}$ & $\underline{89.33\!\pm\!4.62}$ & $88.00$ & $\underline{90.00}$ & $\mathbf{54.00}$ \\
\bottomrule
\end{tabular*}

\end{table*}

\begin{figure}[!tbp]
\centering
\includegraphics[width=\linewidth]{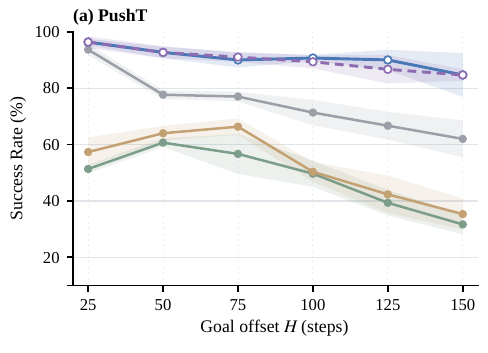}\par\vspace{\paperpanelskip}
\includegraphics[width=\linewidth]{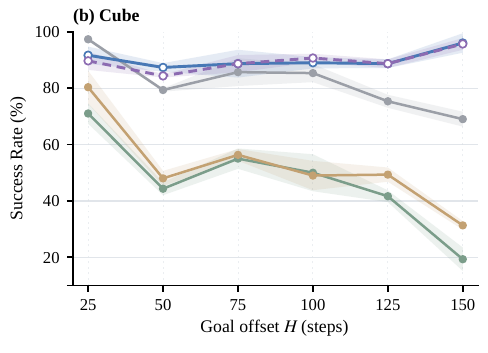}\par\vspace{\paperpanelskip}
\includegraphics[width=\linewidth]{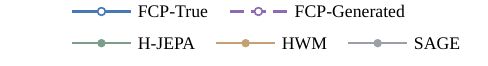}
\caption{\textbf{Performance across goal offsets ($\uparrow$ better).} PushT and Cube at six offsets, each with its own task set. Bands show $\pm1$ SD.}
\label{fig:horizons}
\end{figure}

\subsection{Closed-Loop World-Model Planning}
\label{sec:control}
At each replanning step, we update $c_t$ and $h_t$ from the latest observations while keeping the final goal $z_g$ fixed. We draw $M$ independent complete FCG--FGSS samples, each producing a future context and a near-term subgoal $\hat z^{+(m)}$. We average the subgoals to obtain the target for lower-level planning,
\begin{equation}
 y_t=\frac{1}{M}\sum_{m=1}^{M}\hat z^{+(m)}.
 \label{eq:aggregation}
\end{equation}

For the main benchmarks, the lower-level controller follows model predictive control (MPC). A frozen action prior conditioned on the current latent state and $y_t$ initializes the action-sampling distribution. The frozen world model predicts the outcome of each candidate action sequence, and the planner evaluates its cost $J(\mathbf a_t;y_t)$ using Eq.~\ref{eq:local-cost}. CEM~\cite{cem} iteratively selects low-cost elite sequences and updates the sampling distribution to refine the action plan.

The controller executes an initial segment of the selected action sequence, updates its observation history, and replans. When no more than 30 action steps remain in the execution budget, the controller plans directly toward the final goal, $y_t=z_g$.

\section{Experiments}
\label{sec:experiments}
We evaluate long-horizon task completion and examine how future-context prediction and decomposed subgoal generation contribute to planning. We then analyze route choices, subgoal offsets, and world-model backbones, followed by trajectory alignment and physical PushT evaluation.

\subsection{Experimental Setup}
We evaluate six environments using offline data from three sources. PushT and OGBench Cube~\cite{ogbench} use the LeWM datasets~\cite{lewm}. LIBERO Scene2 and Caddy~\cite{libero} use data collected by SAGE~\cite{sage}. Visual AntMaze D3 and FourRoom use the H-JEPA datasets~\cite{hjepa}. Success rate is the primary planning metric. PushT and Cube additionally evaluate goals at six temporal offsets, $H\in\{25,50,75,100,125,150\}$.

In the main benchmarks, we compare FCP and its structural ablations with LeWM, SAGE, Diffuser, LBP, and CoGHP within each environment using a shared frozen LeWM and the MPC--CEM controller described in Sec.~\ref{sec:control}. Their action priors use a frozen Transformer--GMM~\cite{sage} with three blocks, hidden width 512, eight attention heads, and eight Gaussian components. Conditioned on the observation context and planning target, the prior predicts a Gaussian-mixture distribution over action sequences to initialize the CEM search. The frozen LeWM evaluates candidate sequences, and CEM iteratively refines the sampling distribution. HWM and H-JEPA are evaluated with their native hierarchical controllers.

For the structural comparisons, Subgoal-Only, Joint, and FCP use identical MPC--CEM settings and $M=8$ complete upper-level samples per replanning step. Their upper-model parameter counts differ by at most $3.52\%$, and each complete sample uses sixteen velocity-field evaluations. FCP defaults to a subgoal offset of $\Delta=10$, three future nodes, and eight Euler steps per flow. FCP-True trains FGSS with demonstrated futures, while FCP-Generated uses futures predicted by FCG. Both variants use FCG-generated futures at deployment.

\subsection{Long-Horizon Planning Performance}
\label{sec:exp-performance}
\paragraph{Task completion.}
Table~\ref{tab:main} shows that future-conditioned subgoals improve complete-task planning across manipulation and navigation. On full-task PushT, FCP-True achieves $86.82\%$ success, exceeding CoGHP, the strongest evaluated external baseline, by $18.64$ percentage points. On Scene2 and Caddy, FCP-Generated improves over SAGE by $22.00$ and $16.67$ points, respectively. SAGE already supplies intermediate targets to local action planning. FCP's gains therefore support a further role for predicted task continuations in choosing these targets. Under the shared LeWM and MPC--CEM interface, conditioning the next target on later states helps translate local action optimization into complete-task success. This benefit also extends to navigation. FCP-True reaches $97.33\%$ on AntMaze D3 and $100\%$ on FourRoom at $H=100$, compared with $70.00\%$ and $26.00\%$ for H-JEPA. The results indicate that future-guided target selection can support successive local decisions across both object manipulation and navigation.

\paragraph{More distant goals.}
Figure~\ref{fig:horizons} examines how this guidance behaves as the demonstrated goal offset increases while the subgoal offset remains $\Delta=10$. On PushT, FCP-True's advantage over SAGE grows from a small difference at $H=25$ to $22.67$ percentage points at $H=150$. At the latter offset, both FCP variants achieve $84.67\%$, compared with $62.00\%$ for SAGE. On Cube at $H=150$, FCP-True and FCP-Generated achieve $96.00\%$ and $95.67\%$, compared with $69.00\%$. These results are consistent with future context becoming particularly useful when the final goal lies well beyond the next execution target. FCP represents the intervening task progression through sparse future states and uses that context to generate a near-term target at each replanning step. This allows long-range task information to guide a sequence of local action searches.

\Needspace{6\baselineskip}
\subsection{Predictive Utility of Future Context}
\label{sec:exp-prediction}
\paragraph{Fixed-capacity prediction.}
We test whether future context helps predict the ten-step latent displacement $\delta z=z_{t+10}-z_t$. We compare five input configurations on the same evaluation windows: current and goal features alone, or these features augmented with demonstrated, FCG-generated, Joint-generated, or shuffled future features. Shuffling is performed within each goal offset while retaining the endpoint features. Principal component analysis (PCA)~\cite{pca}, fitted on 16,384 windows, independently reduces each input configuration to 64 dimensions. Each condition uses three linear readouts fitted on 32,768 windows each, keeping prediction capacity fixed. Mean squared error (MSE) measures squared prediction error in latent displacement, while cosine distance measures disagreement between predicted and demonstrated displacement directions; lower is better for both.

\begin{figure}[!t]
\centering
\includegraphics[width=\linewidth,trim=0 6.5bp 0 2bp,clip]{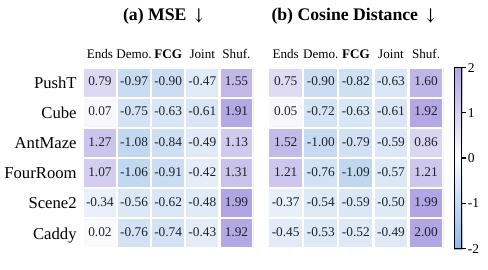}
\caption{\textbf{Future context improves local prediction ($\downarrow$ better).} Across PushT, Cube, AntMaze, FourRoom, Scene2, and Caddy, equal-capacity linear readouts predict ten-step latent displacements. Ends uses current and goal features. Demo., FCG, and Joint augment these endpoint features with demonstrated, FCG-generated, and Joint-generated future features, respectively. Shuf. retains the endpoint features while shuffling future features within each goal offset. Each input configuration is independently reduced to 64 dimensions using PCA. Colors show error z-scores within each row: zero denotes the row mean, negative values indicate lower errors, and positive values indicate higher errors.}
\label{fig:probe}
\end{figure}

Demonstrated futures reduce MSE relative to endpoints across all six environments, showing that later states provide useful information about the next local change. FCG futures also improve prediction, reducing MSE by $11.81\%$ on PushT and $13.81\%$ on FourRoom (Fig.~\ref{fig:probe}). Shuffled futures produce higher MSE than FCG futures in every environment and exceed endpoint-only error in five. These results indicate that useful future context must correspond to the current task.

\paragraph{Residual correction and fitting scale.}
On PushT, we freeze an endpoint predictor and compare corrections using 64 additional features from endpoints, demonstrated futures, FCG futures, or shuffled futures. We vary the readout fitting set from 512 to 32,768 windows and average three fits at each size.

\begin{figure}[!htbp]
\centering
\includegraphics[width=\linewidth,trim=0 5bp 0 4.5bp,clip]{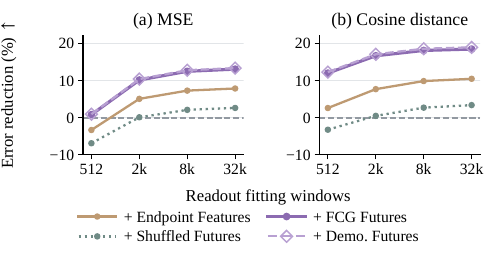}
\caption{\textbf{Residual correction of local predictions ($\uparrow$ better).} On PushT, we test whether future context provides predictive information beyond current and goal features. At each fitting-set size, a linear predictor uses 64-dimensional PCA-compressed endpoint features to predict ten-step latent displacements and is then frozen. Each correction branch predicts its residual error using 64 additional PCA-compressed features from endpoints, demonstrated futures, FCG futures, or shuffled futures. Curves show percent error reduction relative to the frozen predictor as the fitting set increases from 512 to 32,768 windows.}
\label{fig:residual-control}
\end{figure}

The MSE reduction from FCG futures relative to the endpoint predictor grows from $0.82\%$ to $13.09\%$, indicating that larger fitting sets help the readout exploit future features. FCG futures outperform additional endpoint features at every scale and closely track demonstrated futures. At 32,768 windows, they reduce MSE and cosine distance by $5.66\%$ and $8.95\%$, respectively, relative to additional endpoint features (Fig.~\ref{fig:residual-control}).

\subsection{Effect of Decomposed Generation}
\label{sec:exp-decomposition}
\paragraph{From future modeling to decomposed solving.} On full-task PushT, success rises from $54.32\%$ for Subgoal-Only to $80.23\%$ for Joint and $86.82\%$ for FCP-True. Joint adds later-state prediction to near-term target generation; FCP further separates these roles by completing the future context before solving the target. FCP-Generated also improves over Joint on Scene2 and Caddy. The two improvements support modeling subsequent task states and then using them as a fixed reference for an independent subgoal solver.

\paragraph{Future source under a fixed solver.}
We compare direct Joint, Joint futures followed by FGSS, and FCG futures followed by FGSS on 200 validation windows per environment. Predictions become inputs to the next recursive call without new environment observations. Target MSE measures the mean squared difference between the recursively predicted latent state and the fixed final goal. Both conditional schemes use the same frozen FGSS from FCP-True within an environment. PushT and Cube use one draw per call. Scene2 and Caddy use eight draws per call. Each scheme uses the same draw count within an environment. At the tenth call, FCG followed by FGSS lowers target MSE relative to direct Joint in all four environments. It also lowers MSE relative to Joint futures under the same FGSS in all four environments (Table~\ref{tab:solver}).

\begin{table}[!htbp]
\centering
\caption{\textbf{Future source under a fixed subgoal solver ($\downarrow$ better).} Open-loop target MSE after 10 recursive predictions. Parentheses give Euler integration counts; arrows indicate future-to-subgoal conditioning. Within each environment, both conditional rows share the same frozen FGSS checkpoint from FCP-True.}
\label{tab:solver}
\tablefont
\begin{tabular*}{\linewidth}{@{\extracolsep{\fill}}lrrrr@{}}
\toprule
Generation scheme & \multicolumn{1}{c}{PushT} & \multicolumn{1}{c}{Cube} & \multicolumn{1}{c}{Scene2} & \multicolumn{1}{c@{}}{Caddy} \\
\midrule
Joint (16) & $0.1820$ & $0.5827$ & $0.0217$ & $0.0360$ \\
Joint (8) $\to$ FGSS (8) & $0.1691$ & $0.6353$ & $0.0217$ & $0.0351$ \\
FCG (8) $\to$ FGSS (8) & $\mathbf{0.1476}$ & $\mathbf{0.5724}$ & $\mathbf{0.0153}$ & $\mathbf{0.0346}$ \\
\bottomrule
\end{tabular*}

\end{table}

Generated-context training further lets FGSS learn the mapping from FCG predictions to demonstrated subgoals. It raises Scene2 success from $61.33\%$ with demonstrated-context training to $70.67\%$, and Caddy from $66.00\%$ to $74.67\%$. Demonstrated-context training gives the stronger full-task PushT and AntMaze results (Table~\ref{tab:main}).

\paragraph{Temporal coverage of future context.}
With three nodes, uniform placement outperforms early and late placement on PushT and Cube (Table~\ref{tab:layout}). Covering different stages of the remaining task gives the solver a more effective reference than concentrating nodes in one part of the continuation. Increasing the uniform node count from one to three improves PushT and Cube. Three nodes give the highest success on PushT, while seven slightly improve Cube. On AntMaze, three uniformly placed nodes achieve the highest reported success, $97.33\%$. Additional nodes provide denser context, but errors in their predicted states can limit its usefulness as a condition for subgoal solving. We therefore use three uniformly placed nodes to provide sparse context spanning subsequent task progress.

\begin{table}[!htbp]
\centering
\caption{\textbf{Future context: position and node count.} FCP-True success (\%, $\uparrow$) with eight complete samples ($M=8$), matching the main benchmark. Positions are relative to the interval from subgoal to final goal: Uniform spaces nodes evenly ($K=1$: midpoint), while Early and Late use its first and second halves. Bold marks the highest reported mean.}
\label{tab:layout}
\tablefont
\begin{tabular*}{\linewidth}{@{\extracolsep{\fill}}lrrr@{}}
\toprule
Future context & \multicolumn{1}{c}{PushT} & \multicolumn{1}{c}{Cube} & \multicolumn{1}{c@{}}{AntMaze} \\
 & \multicolumn{1}{c}{Full task} & \multicolumn{1}{c}{Segmented} & \multicolumn{1}{c@{}}{D3} \\
\midrule
Uniform ($K=3$) & $\mathbf{86.82}$ & $90.22\!\pm\!1.77$ & $\mathbf{97.33\!\pm\!1.15}$ \\
Early ($K=3$) & $84.55$ & $87.72\!\pm\!1.18$ & $94.00\!\pm\!1.63$ \\
Late ($K=3$) & $81.14$ & $85.56\!\pm\!2.36$ & $93.33\!\pm\!2.49$ \\
Uniform ($K=1$) & $84.32$ & $86.06\!\pm\!0.42$ & $91.33\!\pm\!6.80$ \\
Uniform ($K=7$) & $85.45$ & $\mathbf{90.56\!\pm\!0.59}$ & $94.67\!\pm\!0.94$ \\
\bottomrule
\end{tabular*}

\end{table}

\subsection{Future Context and Route Choice}
\label{sec:routes}
\begin{figure*}[!tbp]
\centering
\begin{subfigure}[t]{.485\linewidth}
 \centering
 \parbox[c][180pt][c]{\linewidth}{\centering \includegraphics[width=\linewidth,height=180pt,keepaspectratio]{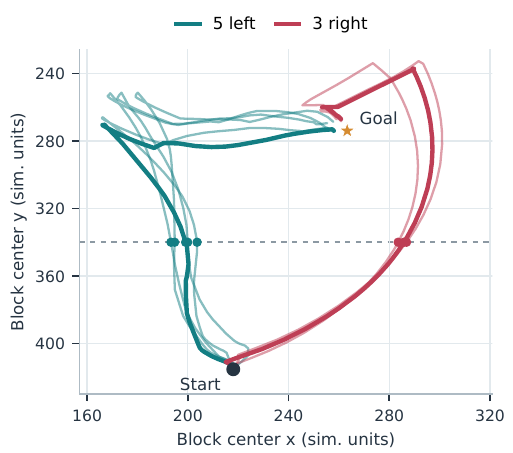}}
 \caption{Rollouts from the original start}\label{fig:sampled-routes}
\end{subfigure}\hfill
\begin{subfigure}[t]{.485\linewidth}
 \centering
 \parbox[c][180pt][c]{\linewidth}{\centering \includegraphics[width=\linewidth,height=180pt,keepaspectratio]{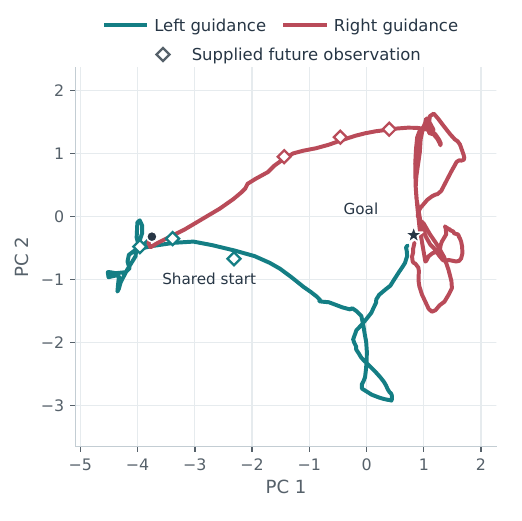}}
 \caption{Executions with fixed future guidance}\label{fig:guided-futures}
\end{subfigure}
\caption{\textbf{Sampled and guided route choices in PushT.} \textbf{(a)} Eight sampled rollouts on one task share the original start and goal. Circles mark the first crossing of the dashed line at $y=340$, with sides split at $x=240$. \textbf{(b)} Two executions share the same current observation and goal and are guided by future observations selected from different routes. Paths share a PCA projection of standardized agent and block positions and sine and cosine of the block angle. Diamonds mark the future observations supplied to FGSS.}
\label{fig:routes}
\end{figure*}

\paragraph{Sampling different routes for one task.}
We vary the first FCG draw while fixing the initial state, goal, first FGSS noise, and action-search seeds. Five of the eight executions take the left route and three take the right; all reach the same goal (Fig.~\ref{fig:sampled-routes}). These results show that the same task admits multiple successful routes and that sampling future contexts captures alternative task continuations.

\paragraph{Guiding route choice with future observations.}
We select different future observations to condition FGSS while keeping the current observation and goal fixed. The resulting executions follow different routes to the same goal (Fig.~\ref{fig:guided-futures}), showing how future context guides route choice through near-term subgoal generation.

\begin{figure}[!htbp]
\centering
\includegraphics[width=\linewidth]{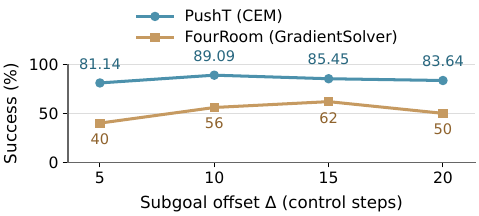}
\caption{\textbf{FCP-True success by subgoal offset.} PushT uses CEM for action search, while FourRoom ($H=125$) uses gradient-based optimization (GradientSolver). Both settings use one complete sample ($M=1$) without an action prior. Prediction distance, action-search horizon, and execution interval vary together, with tasks and action budgets fixed within each environment.}
\label{fig:offset}
\end{figure}

\begin{figure*}[!t]
 \centering
 \includegraphics[width=.84\linewidth]{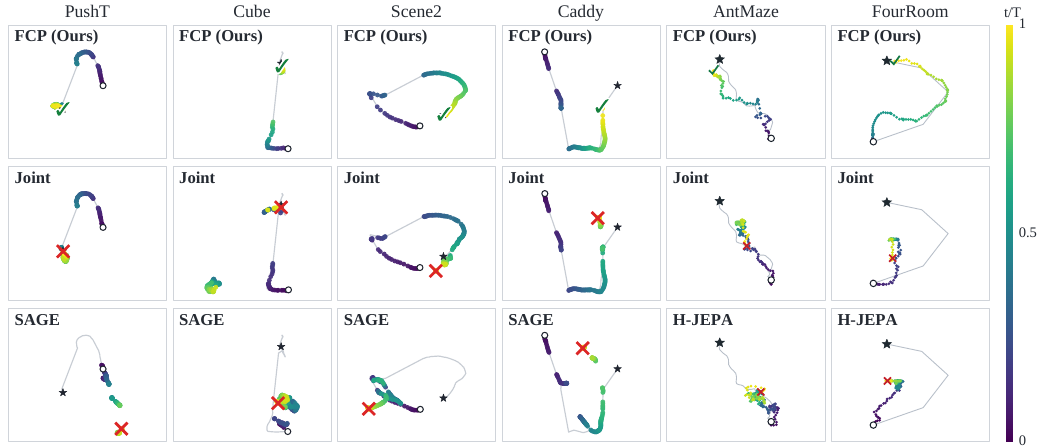}\par\vspace{\paperpanelskip}
 {\footnotesize
\textcolor[HTML]{BEC6D2}{\rule[.5ex]{1.5em}{1pt}} Expert trajectory\quad
{\fontsize{10}{10}\selectfont$\circ$} Start\quad {\fontsize{10}{10}\selectfont$\bigstar$} Goal\quad
\raisebox{-0.15em}{\includegraphics[height=1.1em]{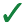}} Success\quad
\raisebox{-0.15em}{\includegraphics[height=1.1em]{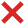}} Failure
}

 \caption{\textbf{Early progress and terminal arrival across six environments.} Rows show FCP, Joint, and SAGE/H-JEPA, respectively. Within each environment, methods share the same initial state, goal, expert reference trajectory, action budget, and axes. Navigation trajectories use simulator XY coordinates. Gray lines show expert trajectories. Colored points represent executed states sampled every two actions, including the final state; purple to yellow indicates time normalized to $[0,1]$ within each execution. Executions end at first success or the action budget; checkmarks and crosses indicate success and failure.}
 \label{fig:trajectories}
\end{figure*}

\Needspace{4\baselineskip}
\subsection{Subgoal Offset and Execution Interval}
\label{sec:subgoal-offset}
FCP-True uses one complete sample ($M=1$) without an action prior. We test $\Delta\in\{5,10,15,20\}$ on 440 complete PushT tasks using CEM and fifty FourRoom $H=125$ tasks using GradientSolver, with budgets of 300 and 350 actions, respectively. Prediction distance, search horizon, and execution interval vary together.

PushT peaks at $\Delta=10$ ($89.09\%$), while FourRoom peaks at $\Delta=15$ ($62\%$; Fig.~\ref{fig:offset}). These results suggest different effective reaching horizons for local control with world models across environments. Offset selection should match local reaching capabilities to exploit planning and execution strengths at each length.

\subsection{Planning across Frozen World Models}
\label{sec:backbone-comparison}
We evaluate FCP-True on full-task and segmented PushT and segmented Cube with LeWM, LeWM with Matryoshka Representation Learning (MRL), Sub-JEPA, and Hamiltonian JEPA, training FCG, FGSS, and action priors for each frozen model (Table~\ref{tab:backbones}). LeWM+MRL improves mean success in all three settings, gaining $2.50$ percentage points on full-task PushT. Retaining the first 128 latent coordinates reduces future-context and subgoal prediction dimensionality. Sub-JEPA yields larger gains than MRL across settings, including $4.09$ points on full-task PushT, suggesting latent organization also matters. Its subspace regularization may improve task-progress representation and goal matching, benefiting subgoal-guided action search. Hamiltonian JEPA performs below LeWM in all three settings, especially full-task PushT; its dynamics bias does not improve completion with this FCP interface. Latent representations and action predictions shape subgoal quality and candidate costs, affecting prediction, ranking, CEM elite selection, and final plans. The larger full-task differences suggest that repeated replanning depends on consistency between target generation and action evaluation.

\begin{table}[!t]
\centering
\caption{\textbf{FCP-True success across frozen world models (\%, $\uparrow$).} Upper planners and action priors are trained separately for each model. Full task evaluates 440 PushT tasks from initial states to task goals; Segmented averages PushT/Cube window tasks over six goal offsets $H\in\{25,50,75,100,125,150\}$. Task counts and seed statistics follow Table~\ref{tab:main}.}
\label{tab:backbones}
\tablefont
\hypersetup{citecolor=black}
\begin{tabular*}{\linewidth}{@{\extracolsep{\fill}}lrrr@{}}
\toprule
World model & \multicolumn{1}{c}{\shortstack{PushT\\Full task}} & \multicolumn{1}{c}{\shortstack{PushT\\Segmented}} & \multicolumn{1}{c@{}}{\shortstack{Cube\\Segmented}} \\
\midrule
LeWM~\cite{lewm} & $86.82$ & $90.72\!\pm\!0.67$ & $90.22\!\pm\!1.77$ \\
LeWM + MRL~\cite{lewm,mrl} & $89.32$ & $91.06\!\pm\!2.25$ & $91.22\!\pm\!1.42$ \\
Sub-JEPA~\cite{subjepa} & $\mathbf{90.91}$ & $\mathbf{93.11\!\pm\!1.68}$ & $\mathbf{93.00\!\pm\!1.50}$ \\
Hamiltonian JEPA~\cite{hamiltonian} & $66.14$ & $83.78\!\pm\!0.98$ & $87.00\!\pm\!0.60$ \\
\bottomrule
\end{tabular*}

\end{table}

\begingroup
\begin{table}[!t]
\centering
\caption{\textbf{Initial and final execution alignment.} DTW measures deviation between executed and expert reference trajectories after temporal alignment; lower values indicate closer alignment. We compare the first and last 25 executed actions to assess early task progression and terminal alignment. FCP uses True for PushT/Cube and Generated for Scene2/Caddy. Methods share valid segment tasks.}
\label{tab:dtw}
\tablefont
\begin{tabular*}{\linewidth}{@{\extracolsep{\fill}}llrrr@{}}
\toprule
Task & \multicolumn{1}{c}{Segment} & \multicolumn{1}{c}{SAGE} & \multicolumn{1}{c}{Joint} & \multicolumn{1}{c@{}}{FCP} \\
\midrule
\multirow{2}{*}{PushT} & Initial 25 & $0.2304$ & $0.1318$ & $\mathbf{0.1118}$ \\
 & Final 25 & $0.6483$ & $0.4543$ & $\mathbf{0.3683}$ \\
\addlinespace[2pt]
\multirow{2}{*}{Cube} & Initial 25 & $0.4935$ & $0.3415$ & $\mathbf{0.3234}$ \\
 & Final 25 & $1.1347$ & $1.0577$ & $\mathbf{1.0316}$ \\
\addlinespace[2pt]
\multirow{2}{*}{Scene2} & Initial 25 & $0.0273$ & $0.0265$ & $\mathbf{0.0261}$ \\
 & Final 25 & $0.0810$ & $0.0483$ & $\mathbf{0.0452}$ \\
\addlinespace[2pt]
\multirow{2}{*}{Caddy} & Initial 25 & $0.0126$ & $0.0139$ & $\mathbf{0.0121}$ \\
 & Final 25 & $0.0908$ & $0.1029$ & $\mathbf{0.0868}$ \\
\bottomrule
\end{tabular*}

\end{table}
\endgroup

\Needspace{4\baselineskip}
\subsection{Execution Behavior}
\label{sec:exp-execution}
\paragraph{Initial and final alignment.}
We use dynamic time warping (DTW)~\cite{dtw} to measure deviation between executed and reference trajectories after aligning their temporal progression; lower DTW indicates closer reference alignment. We evaluate the initial and final 25 executed actions in PushT, Cube, Scene2, and Caddy to examine early task progression and terminal behavior. FCP achieves lower DTW than Joint and SAGE in both segments across all four settings (Table~\ref{tab:dtw}). On PushT, the absolute DTW reduction achieved by FCP relative to Joint is $4.30$ times as large in the final segment as in the initial segment, showing a larger reduction in reference-trajectory deviation near the end of execution. The gains at both stages suggest that future-conditioned targets support reference-consistent local decisions as the task progresses.

\paragraph{Task progression in recorded executions.}
Figure~\ref{fig:trajectories} illustrates how trajectory alignment relates to task completion in individual executions. The color index $t/T$ denotes the current action step $t$ divided by the execution length $T$. In Scene2, SAGE departs early from the reference process, while Joint initially follows it but ends away from the goal. FCP continues through the task and reaches the target. In both navigation examples, FCP reaches the goal, while Joint and H-JEPA remain unsuccessful through their 350-action budgets. In FourRoom, Joint's trajectory is closer to the expert reference than H-JEPA during early execution, but still fails to complete the task; FCP sustains progress and reaches the target. At each replanning step, FCP refreshes the future context and holds it fixed while solving the next subgoal, conditioning successive local searches on subsequent task states.

\begin{figure}[!htbp]
\centering
\includegraphics[width=\linewidth,height=150pt,keepaspectratio,trim=0 1000bp 0 0,clip]{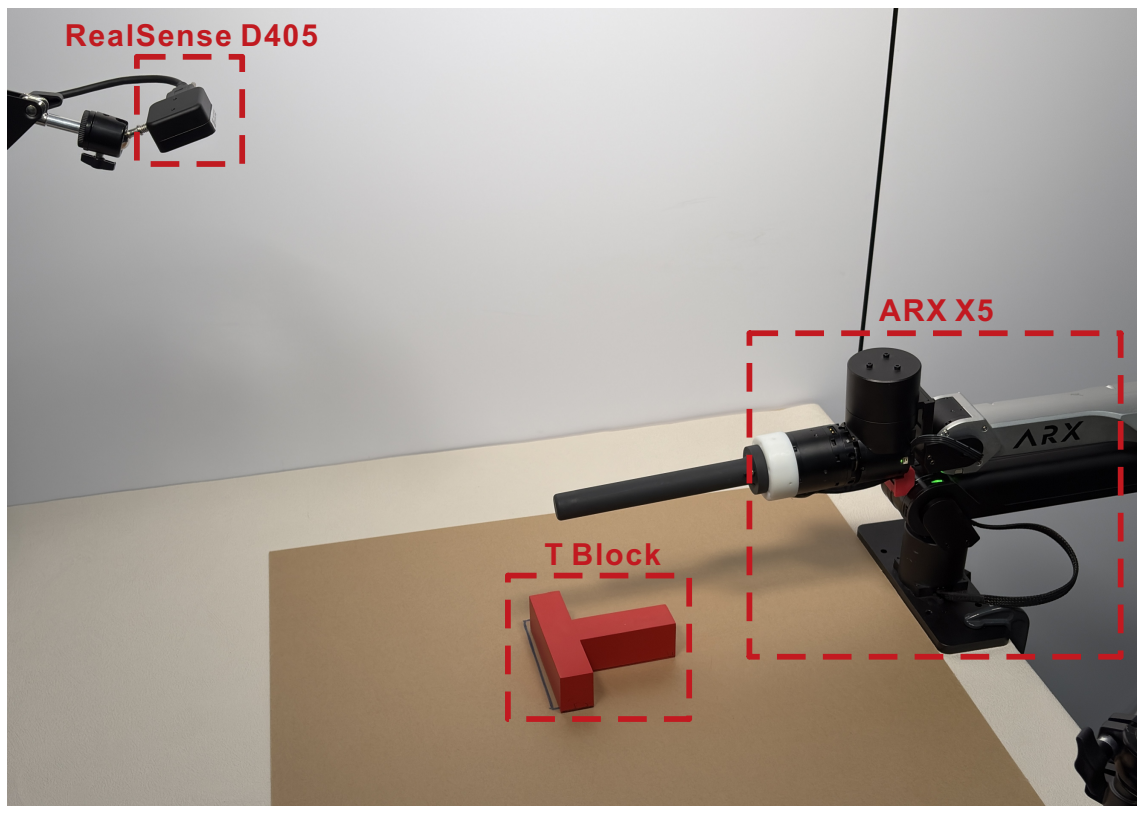}
\caption{\textbf{Physical PushT setup.} An ARX X5 manipulator pushes a T Block toward the target pose. A fixed Intel RealSense D405 camera provides RGB observations for closed-loop planning.}
\label{fig:robot}
\end{figure}
\Needspace{4\baselineskip}
\subsection{Physical PushT Evaluation}
\label{sec:exp-physical}
Physical PushT uses an ARX X5 arm and a fixed Intel RealSense D405 RGB camera (Fig.~\ref{fig:robot}). Images are resized to $224\times224$ before encoding. The world model uses 500 teleoperated demonstrations; the 200 successful trajectories are split into 180 for training FCP and its action prior and twenty for validation. FCP-Generated uses three future nodes, one complete FCG--FGSS sample per replanning step, and eight Euler steps per flow. The frozen action prior initializes CEM with 300 candidates, thirty elites, and thirty iterations. The frozen world model predicts candidate outcomes from a three-frame observation history and evaluates their latent distance to the predicted subgoal. The controller executes the selected sequence of ten absolute end-effector XY targets at 10\,Hz before replanning from new observations.

\begin{figure}[!htbp]
\centering
\includegraphics[width=\linewidth]{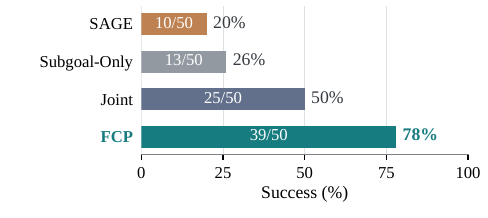}
\caption{\textbf{Success in physical PushT.} Each method is evaluated on 50 matched configurations. FCP denotes FCP-Generated.}
\label{fig:real}
\end{figure}

Each method is evaluated on the same fifty initial task configurations with a 60-second execution budget, excluding planning time. Target coverage is the fraction of the goal region covered by the object, and success requires coverage above $0.85$ continuously for at least $0.5$ seconds, measured in the original-resolution images. FCP-Generated completes 39 trials ($78\%$), compared with 25 ($50\%$) for Joint, thirteen ($26\%$) for Subgoal-Only, and ten ($20\%$) for SAGE (Fig.~\ref{fig:real}). The gain over Joint suggests that completing the future context before solving the next subgoal can improve physical task execution.

\FloatBarrier
\Needspace{4\baselineskip}
\section{Conclusion}
\label{sec:conclusion}
\looseness=-1
We introduced Future Context Planning (FCP), a framework for long-horizon planning with a frozen latent world model. FCP builds on the insight that near-term subgoals should account for task progress beyond their immediate attainment. By separating future-context generation from local subgoal solving, FCP uses a predicted task continuation as an explicit reference for generating subgoals that guide closed-loop action optimization. Representation analyses, structural comparisons, and execution experiments across manipulation and navigation tasks support the effectiveness of this design. These findings suggest that predictive representations of subsequent task progress can help connect long-term objectives with local planning, offering a way to structure long-horizon decisions around what follows each subgoal.

\end{document}